%% file: main.tex
\documentclass[conference]{IEEEtran}

\IEEEoverridecommandlockouts

\usepackage[T1]{fontenc}
\usepackage{lmodern}

\usepackage{cite}

\usepackage{enumitem}
\usepackage{amsmath,amssymb,amsfonts}
\usepackage{algorithmic}
\usepackage{graphicx}
\usepackage{textcomp}
\usepackage{xcolor}
\usepackage{url}
\usepackage{booktabs} 
\usepackage{multirow} 
\usepackage{tikz}
\usetikzlibrary{positioning,arrows.meta,calc}

\usepackage{listings}
\usepackage[most]{tcolorbox}
\def\BibTeX{{\rm B\kern-.05em{\sc i\kern-.025em b}\kern-.08em
    T\kern-.1667em\lower.7ex\hbox{E}\kern-.125emX}}
\begin{document}

\title{ATLAS: Agentic ASR Tuning for\\Research Labor Scaling}


\author{
\IEEEauthorblockN{Masao Someki}
\IEEEauthorblockA{\textit{Language Technologies Institute} \\
\textit{Carnegie Mellon University}\\
Pittsburgh, USA \\
msomeki@andrew.cmu.edu}
\vspace{1em}
\IEEEauthorblockN{Samuele Cornell}
\IEEEauthorblockA{\textit{Language Technologies Institute} \\
\textit{Carnegie Mellon University}\\
Pittsburgh, USA \\
scornel@andrew.cmu.edu}
\and
\IEEEauthorblockN{Kuang-Da Wang}
\IEEEauthorblockA{\textit{Department of Computer Science} \\
\textit{National Yang Ming Chiao Tung University}\\
Hsinchu, Taiwan \\
gdwang.cs12@nycu.edu.tw}
\vspace{1em}
\IEEEauthorblockN{Shinji Watanabe}
\IEEEauthorblockA{\textit{Language Technologies Institute} \\
\textit{Carnegie Mellon University}\\
Pittsburgh, USA \\
swatanab@andrew.cmu.edu}
}

\maketitle

\begin{abstract}
Multilingual automatic speech recognition (ASR) models now cover a wide range of languages, but adapting them to a specific low-resource language still requires substantial research labor.
This labor does not scale easily, because adaptation to each new language remains dependent on human trial-and-error.
We tackle this bottleneck by introducing \textit{A}gentic ASR \textit{T}uning for Research \textit{LA}bor \textit{S}caling (\textit{ATLAS}), an open-source agent workflow built on ESPnet3 that automates iterative  experimentation.
Given a natural-language objective and an initial recipe, ATLAS executes experiments and accumulates empirical knowledge to guide subsequent decisions.
We evaluate ATLAS in two complementary settings: low-resource ASR tasks on seven languages for assessing the agent's capability to autonomously adapt systems,
and the 100-hour subset of LibriSpeech as a controlled setting for analyzing compute and research labor efficiency.
We compare against Optuna, a standard hyperparameter-optimization framework, zero-shot multilingual ASR baselines and expert human tuning in terms of ASR performance.
Results suggest that autonomous agents can reduce manual trial-and-error in low-resource ASR, approaching strong non-agent performance on most languages while requiring substantially less human effort.
\end{abstract}


\input{00_sections/01_intro/01_first_draft}
\input{00_sections/02_related_works/index}
\input{00_sections/03_methods/index}
\input{00_sections/04_experiments/index}

\input{00_sections/05_discussion/index}

\input{00_sections/06_conclusion}
\input{00_sections/xx_acknowledgment}

\section*{AI-Generated Content Disclosure}
Claude Code was used to assist with implementation.
ChatGPT was used for editorial revisions and language refinement. 
The authors conceived the research, designed the methodology, performed the experiments, interpreted the results, and prepared the manuscript. 
All AI-generated content was reviewed, verified, and revised by the authors prior to inclusion in this work.

\bibliographystyle{IEEEtran}
\bibliography{references}

\end{document}

%% file: 00_sections/01_intro/01_first_draft.tex
\section{Introduction}

Recent multilingual speech models have dramatically expanded the nominal language coverage of ASR~\cite{whisper,owsm,mms,usm,omnilingual_asr,xeus,ml_superb,ml_superb2}.
Systems such as Massively Multilingual Speech (MMS)~\cite{mms} provide ASR capability for more than a thousand languages.
However, broad model coverage does not resolve the language-specific adaptation problem.
For many languages, there remains little language-specific research on how to adapt models to obtain strong ASR systems.
Building a strong ASR system for a low-resource language still often requires selecting a pretrained model, adapting a training recipe, tuning hyperparameters, diagnosing failures, and iterating over experiments under tight budgets~\cite{arabic,uyghur,totonac}.
This makes low-resource ASR a concrete example of a broader bottleneck in empirical machine learning:
even when models and compute scale, the experimental workload required to adapt, debug, evaluate, and improve systems remains difficult to scale.
We refer to this iterative experimental work as \textit{research labor}.

At the same time, recent advances in large language models (LLMs) have changed what can be automated in scientific workflows.
Modern LLM agents can write and modify training scripts, inspect logs, summarize failures, and propose follow-up actions~\cite{swe-agent,claude-code,codex}.
These capabilities suggest a new role for LLM agents beyond code completion: as systems that execute and adapt the experimental loop of empirical research~\cite{autoresearch,openresearchclaw}.
This leads to our central question: \textit{can LLM agents help scale the research labor required for low-resource ASR adaptation across languages and datasets?}
We focus on scaling the empirical adaptation loop that follows once a research objective has been specified.


Our contributions are as follows:
\begin{itemize}
    \item We introduce Agentic ASR Tuning for Research Labor Scaling (ATLAS) for recipe-level ASR experimentation on ESPnet3~\cite{espnet,espnet3}. The workflow enables researchers to run agent-driven autonomous research on their own languages and datasets.
    \item We compare ATLAS with Optuna and show that ATLAS achieves a comparable word error rate (WER) while automating a broader research loop and recovering from all diagnosable execution failures.
    \item We show that ATLAS achieves competitive low-resource ASR systems under the same compute budget, with four of seven languages falling within 5 WER of the best non-agent result without human intervention during autonomous research.
\end{itemize}

%% file: 00_sections/02_related_works/index.tex
\section{Related Work}

\input{00_sections/02_related_works/02_auto_ml}
\input{00_sections/02_related_works/01_low_resource_asr}

%% file: 00_sections/02_related_works/02_auto_ml.tex
\subsection{AutoML}

Automating empirical machine learning has a long history in AutoML~\cite{automl}, neural architecture search~\cite{random-search,smac,cma-es,optuna},
where the goal is to reduce manual trial-and-error by searching over predefined configurations, architectures, or training protocols.
These methods have provided the basis for efficient empirical exploration, including Bayesian optimization~\cite{smac,practical-bayesian-optimization} and
evolutionary search~\cite{cma-es}. 
In the speech domain, such search-based automation has also been used as a way to optimize the design decisions for ASR systems.
Early work formulated an ASR system as a black-box function and used methods such as Bayesian optimization and CMA-ES to automatically approach the performance of expert-tuned systems~\cite{blackbox-search}.
This line of work was later extended beyond individual hyperparameter tuning to meta-parameter search that also includes model structure~\cite{moriya-asru,mocma-es,generic}.
Our work builds on this automation perspective, but shifts the researcher's role from specifying a fixed search space to describing a research objective through a natural-language specification.



%% file: 00_sections/02_related_works/01_low_resource_asr.tex
\subsection{Low-Resource ASR}

Recent multilingual foundation models provide zero- and few-shot ASR across thousands of languages~\cite{whisper,owsm,mms,usm,omnilingual_asr,xeus,ml_superb,ml_superb2}
Accordingly, recent work has explored adding or adapting to new languages through parameter-efficient fine-tuning, low-rank adaptation, prompt tuning, and meta in-context learning~\cite{learn-dont-forget,dual-pipeline-lora,language-aware-prompt,smile}.
However, performance remains uneven for low-resource and long-tail languages, leaving substantial language-specific experimentation.
We study whether LLM agents can automate this adaptation process.

%% file: 00_sections/03_methods/index.tex
\section{Problem Formulation}


\input{00_sections/03_methods/02_formulation}
\input{10_figures/tikz_fig2}

\input{00_sections/03_methods/03_parallelization}

%% file: 00_sections/03_methods/02_formulation.tex
\input{10_figures/trial_structure}
We model empirical research labor as a sequential process of updating a research state $s$ through experimental actions.
At step $t$, the agent observes the current research state:
\begin{equation}\label{eq:research-state}
s_t = (\mathcal{E}_t, \mathcal{K}_t, \mathcal{R}, p),
\end{equation}
where $\mathcal{E}_t$ denotes accumulated empirical evidence from previous trials,
$\mathcal{K}_t$ denotes accumulated knowledge,
$\mathcal{R}$ denotes the reference research environment including code, configurations, datasets, and historical logs,
and $p$ is the research objective, which is a human-written prompt for autonomous research labor.
Figure~\ref{fig:arl-evidence-knowledge-examples} shows an example of accumulated evidence $\mathcal{E}_t$ and accumulated knowledge $\mathcal{K}_t$.
Figure~\ref{fig:workflow} shows how ATLAS operationalizes this state update by proposing, implementing, running, debugging, and summarizing trials to update $\mathcal{E}_t$ and $\mathcal{K}_t$.

Given the state in~\eqref{eq:research-state}, the agent selects the next trial $r_t = \texttt{Propose}(s_t)$, where $r_t$ includes new trial configurations such as a configuration patch.
Executing the research operation produces new empirical evidence: $e_{t+1} = \texttt{Run}(r_t)$, where $\texttt{Run}$ is the process of executing a trial.
This evidence is first added to the accumulated evidence set and then interpreted to update the agent's knowledge:
\begin{align}
\mathcal{E}_{t+1} &= \mathcal{E}_t \cup {(r_t, e_{t+1})},
\label{eq:update_evidence} \\
\mathcal{K}_{t+1} &= \mathcal{K}_t \cup {\texttt{Interpret}(r_t,e_{t+1})}.
\label{eq:update_knowledge}
\end{align}
Here, $\mathrm{Interpret}(r_t, e_{t+1})$ denotes the LLM-side
analysis step that maps a trial and its raw outputs, such as
training logs, validation metrics, and error messages, into
natural-language knowledge about which experimental directions
were supported, contradicted, or should be deferred in subsequent trials.

%% file: 10_figures/trial_structure.tex
\begin{figure}[t]
\centering

\begin{minipage}[t]{0.5\linewidth}
\centering
{\bfseries Evidence $\mathcal{E}_t$}

\vspace{1mm}

\includegraphics[
    width=0.95\linewidth,
    trim=4cm 18.8cm 10cm 4.5cm,
    clip
]{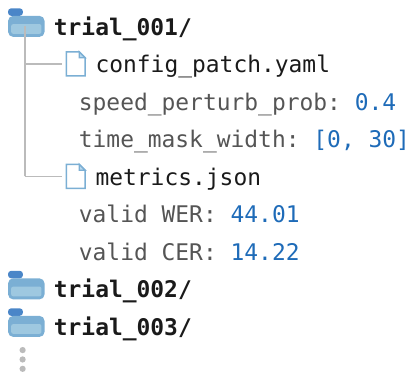}
\end{minipage}
\hfill
\begin{minipage}[t]{0.48\linewidth}
\centering
{\bfseries Knowledge $\mathcal{K}_t$}

\vspace{1mm}

\begin{tcolorbox}[
fontupper=\small,
left=0mm,
right=2mm,
top=1mm,
bottom=1mm,
width=\linewidth,
colback=gray!4,
colframe=black!60,
]
\begin{enumerate}[leftmargin=1.4em, labelsep=0.5em]
\setlength\itemsep{0.2mm}
\item Keep the accepted augmentation stack as the working baseline.
\item Finish conservative tokenizer sweeps at 3500 and 4000 BPE.
\item Defer warmup, optimizer, and code-heavy tokenizer changes.
\end{enumerate}
\end{tcolorbox}
\end{minipage}

\caption{Example of empirical evidence from 3 trials and accumulated knowledge in ATLAS. The left panel shows trial artifacts corresponding to accumulated evidence $\mathcal{E}_t$, while the right panel shows the resulting accumulated knowledge $\mathcal{K}_t$ produced by \textsc{Interpret}.}
\label{fig:arl-evidence-knowledge-examples}
\end{figure}

%% file: 10_figures/tikz_fig2.tex
\begin{figure}[t]
\centering
\resizebox{\linewidth}{!}{%
\begin{tikzpicture}[
node distance=6mm and 5mm,
box/.style={
draw,
rounded corners=2pt,
align=center,
minimum height=8mm,
minimum width=17mm,
font=\large
},
arrow/.style={-Latex, thick}
]

\node[align=right, font=\large] (input) {
\texttt{program.md}\\
Initial Recipe\\
Dataset
};

\node[box, right=9mm of input] (propose) {
Propose\\
$\displaystyle r_t=\mathrm{Propose}(s_t)$
};

\node[box, right=of propose] (run) {
Run\\
(ESPnet3)\\
$\displaystyle e_{t+1}=\mathrm{Run}(r_t)$
};

\node[box, above=of run] (implement) {
Implement
};

\node[box, below=of run] (debug) {
Debug
};

\node[box, right=12mm of run, yshift=15mm] (collect) {
Collect Result\\
$\displaystyle e_{t+1}$
};

\node[box, below=of collect] (interpret) {
Summarize \& Analyze\\
$\displaystyle \mathrm{Interpret}(r_t,e_{t+1})$
};

\node[box, below=of interpret] (update) {
Update Knowledge\\
$\displaystyle \mathcal{E}_{t+1},\mathcal{K}_{t+1}$
};

\draw[arrow, shorten >=3pt, shorten <=3pt]
(input.east) -- (propose.west);

\draw[arrow]
(propose.east) -- (run.west);

\draw[arrow]
(propose.north) |- (implement.west);

\draw[arrow]
(implement.south) -- (run.north);

\draw[arrow]
([xshift=-4pt]run.south) --
([xshift=-4pt]debug.north);

\draw[arrow]
([xshift=4pt]debug.north) --
([xshift=4pt]run.south);

\draw[arrow]
(run.north east)
-- ++(0,6mm)
|- (collect.west);

\draw[arrow]
(collect.south) -- (interpret.north);

\draw[arrow]
(interpret.south) -- (update.north);

\draw[arrow]
(update.south)
-- ++(0,-12mm)
-| (propose.south);

\end{tikzpicture}%
}

\caption{
ATLAS research workflow.
ATLAS iteratively proposes, implements, runs, monitors, debugs,
and summarizes experiments while updating knowledge for subsequent trials.
}
\label{fig:workflow}
\end{figure}
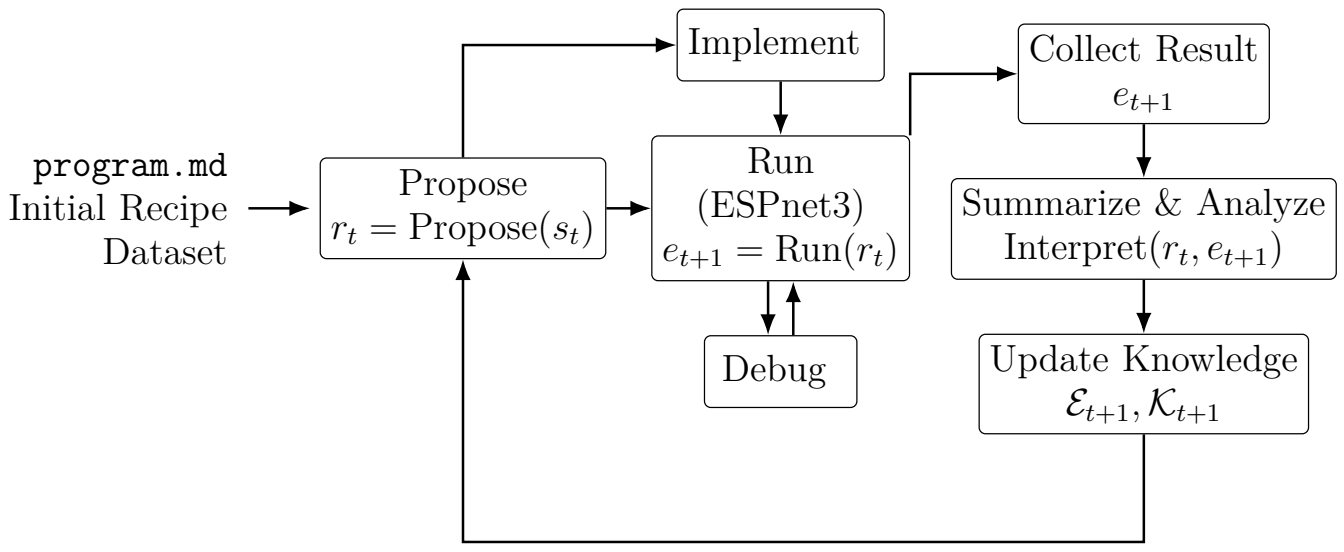

%% file: 00_sections/03_methods/03_parallelization.tex
\input{20_tables/eq_impl_map}

\begin{equation}
\mathcal{B}_k = \{r_k^{(1)}, r_k^{(2)}, \ldots, r_k^{(m)}\} = \mathrm{Propose}(s_k),
\end{equation}
where each $r_k^{(i)}$ is a candidate trial, and $m$ denotes the number of
trials proposed in parallel. With a slight abuse of notation, once trials are
completed we index them by a single identifier $(i)$ over the completed set,
dropping the proposal-time subscript $k$.

At a later update time $u > k$, let
$\mathcal{C}_u \subseteq \bigcup_{k<u} \mathcal{B}_k$
denote the set of completed trials incorporated at update time $u$. The batched
trials in (4) can be executed independently and may finish at different times:
\begin{equation}
e_u^{(i)} = \mathrm{Run}(r^{(i)}), \quad r^{(i)} \in \mathcal{C}_u.
\end{equation}
The agent then incorporates the completed batched evidence into its research
state:
\begin{align}
\mathcal{E}_{u+1} &= \mathcal{E}_u \cup \{(r^{(i)}, e_u^{(i)}) \mid r^{(i)} \in \mathcal{C}_u\}, \label{eq:async_evidence}\\
\mathcal{K}_{u+1} &= \mathcal{K}_u \cup \{\mathrm{Interpret}(r^{(i)}, e_u^{(i)}) \mid r^{(i)} \in \mathcal{C}_u\}.\label{eq:async_knowledge}
\end{align}
This asynchronous formulation of Eqs.~\eqref{eq:async_evidence}--\eqref{eq:async_knowledge} extends the sequential update in
Eqs.~\eqref{eq:update_evidence}--\eqref{eq:update_knowledge} by allowing the agent to revise its research state whenever new trials
finish.

%% file: 20_tables/eq_impl_map.tex
\begin{table}[t]
\centering
\small
\caption{Correspondence between the formulation in Section~III and the ATLAS implementation.}
\label{tab:formulation_mapping}
\begin{tabular}{lp{7cm}}
\hline
\textbf{Symbol} & \textbf{ATLAS implementation} \\
\hline
$R$ & ESPnet3 research environment (recipes, code, datasets, logs, checkpoints) \\
$p$ & Human-written research objective (\texttt{program.md}) \\
$r_t$ & Proposed experiment (recipe/configuration patch or implementation change) \\
$e_t$ & Raw trial outputs (training logs, validation metrics, error messages, runtime traces) \\
$E_t$ & Accumulated empirical evidence from completed trials \\
$K_t$ & Agent-generated research knowledge summarized from $E_t$ \\
Propose & LLM proposes the next experiment based on $(E_t,K_t,R,p)$ \\
Run & Execute the experiment in ESPnet3 and collect results \\
Interpret & Analyze trial outcomes and convert them into reusable knowledge \\
\hline
\end{tabular}
\end{table}

%% file: 00_sections/04_experiments/index.tex
\section{Experimental Setup}

Our experiments are organized into two evaluation settings.
The first is a low-resource ASR setting, which evaluates what types of autonomous research labor can be performed in realistic research environments.
The second is a controlled ASR setting that analyzes how design choices such as prompt design and early stopping affect research labor efficiency.

\input{20_tables/tab_languages_datasets}
\input{00_sections/04_experiments/01_setup}

\input{20_tables/low_resource_setup}
\input{20_tables/low_resource_wer}

\input{00_sections/04_experiments/06_librispeech}

\section{Results}

\input{00_sections/04_experiments/10_low_resource_results}
\input{20_tables/research_labor_metrics}
\input{00_sections/04_experiments/11_ls100_results}

\input{00_sections/04_experiments/12_knowledge_accumulation}

\input{00_sections/04_experiments/13_cost}

%% file: 20_tables/tab_languages_datasets.tex
\begin{table}[t]
  \centering
  \caption{Target languages, macro-regions, and datasets used for low-resource ASR adaptation. Hours are reported as train/validation/test splits.}
  \label{tab:languages-datasets}
  \footnotesize
  \setlength{\tabcolsep}{3pt}
  \resizebox{\linewidth}{!}{%
    \begin{tabular}{llllc}
      \hline
    \textbf{Language} & \textbf{ID} & \textbf{Region} & \textbf{Dataset} & \textbf{Hours} \\
    \hline
    Arabic (Lebanon) & ara & Asia & CV~\cite{commonvoice}+MASC~\cite{masc} & 32 + 15.8 / 1.0 / 0.2 \\
    Uyghur & uig & Asia & THUYG-20~\cite{THUGY20_2015,THUGY20_sre_2015} & 20.2 / 1.1 / 2.7 \\
    Totonac & tto & NA & Totonac Resources~\cite{totonac} & 5.6 / 0.5 / 0.7 \\
    Maori & mri & Oceania & FLEURS~\cite{fleurs} & 18.2 / 2.3 / 5.8 \\
    Irish & gle & Europe & FLEURS & 12.1 / 1.5 / 3.5 \\
    Kabuverdianu & kea & Africa & FLEURS & 10.5 / 1.3 / 3.3 \\
    Welsh & wel & Europe & FLEURS & 12.2 / 1.8 / 4.3 \\
      \hline
    \end{tabular}%
  }
  \begin{flushleft}
\footnotesize
\textit{Note:} CV = CommonVoice, NA = North America
\end{flushleft}
\end{table}

%% file: 00_sections/04_experiments/01_setup.tex
\subsection{Low-resource ASR}
\label{ssec:task-and-baseline}

We use low-resource ASR as our primary testbed, because adapting a pretrained model to each language requires exactly the iterative experimentation ATLAS is designed to automate.
We use seven low-resource language tasks shown in Table~\ref{tab:languages-datasets} that cover different adaptation scenarios: Lebanese Arabic as a dialectal ASR task, Uyghur as a medium-scale low-resource setting, Totonac as an endangered-language setting, and four FLEURS languages as coverage-oriented tasks across diverse regions.
For Lebanese Arabic, the exact CommonVoice~\cite{commonvoice} version used in the reference study was unavailable, so we used CommonVoice v25 and randomly sampled approximately 32 hours of Arabic speech to match the original setup scale.
For each language, we evaluate how closely ATLAS can approach strong non-agent baselines under the same fixed compute budget, starting from the same dataset, initial recipe, and human-provided research objective.
To make the comparison controlled, we allocate 40 GPU hours to each language.

We compare ATLAS with four types of baselines:
published reference results~\cite{arabic,uyghur,totonac},
MMS zero-shot evaluation,
Optuna~\cite{optuna} based MMS fine-tuning,
and expert human tuning.
For Arabic, Totonac, and Uyghur, we use the results reported in the corresponding prior papers as published reference baselines and follow their experimental settings when running fine-tuning baselines.
For the remaining languages, we used the publicly available ESPnet FLEURS recipe baseline~\footnote{\url{https://huggingface.co/espnet/wanchichen_fleurs_asr_ebf_scctc}}. 
%

For zero-shot evaluation, we use MMS 1B because it outperformed
Omnilingual-ASR on our target tasks (Table~\ref{tab:low-resource-wer}).
We omit Totonac because MMS does not support the language and exclude
Uyghur because of transcript-format incompatibility.

As a stronger automatic baseline, we fine-tune MMS with Optuna,
which serves as a representative hyperparameter optimization baseline
within a manually specified MMS fine-tuning search space.
The search space includes full fine-tuning, LoRA~\cite{lora},
optimizer/scheduler settings, and data augmentation, yielding
approximately 13 valid trials per language.
Backbone selection is excluded because supporting multiple model
families would require manually validating recipes for each backbone,
which is precisely the manual effort ATLAS aims to automate.

ATLAS instead starts from a Whisper-medium LoRA recipe and is allowed
to perform broader recipe-level research, including backbone and
tokenizer changes.
The expert human baseline follows the same compute budget and searches
over multiple pretrained models (MMS, Whisper-medium, OWSM-V4,
OWSM-V4-CTC, and Omnilingual-ASR~\cite{omnilingual_asr}),
reporting the best validation configuration on the test set.

%% file: 20_tables/low_resource_setup.tex
\begin{table*}[t]
  \centering
  \small
  \setlength{\tabcolsep}{4pt}
  \caption{Best-performing training setups for each low-resource language.}
  \label{tab:low-resource-setup}
  \resizebox{\linewidth}{!}{
  \begin{tabular}{p{0.14\textwidth}p{0.16\textwidth}r p{0.20\textwidth}p{0.20\textwidth}p{0.26\textwidth}}
    \hline
    Language & Dataset & \multicolumn{1}{c}{WER} & Best backbone / model & Tokenizer / vocabulary & Training strategy \\
    \hline
    Arabic dialect & MASC + CV Arabic & 46.4 & Whisper-medium & built-in & LoRA Fine-tune; first 8 encoder layers frozen \\
    Totonac & Totonac & 55.8 & wav2vec2-XLS-R 300M + CTC head & New tokenizer, vocab size 200 & Frozen feature extractor; trained Transformer layers and CTC head \\
    Uyghur & THUYG-20 & 25.1 & Whisper-medium & built-in & Full fine-tuning \\
    Maori & FLEURS & 27.1 & MMS-1B & built-in & Fine-tune adapter only \\
    Irish Gaelic & FLEURS & 61.9 & MMS-1B & built-in & Fine-tune adapter only \\
    Kabuverdianu & FLEURS & 15.5 & MMS-1B + CTC head & New tokenizer, vocab size 72 & Fine-tune adapter and CTC head \\
    Welsh & FLEURS & 39.6 & OWSM-V4-CTC & built-in & LoRA Fine-tune \\
    \hline
  \end{tabular}
  }
\end{table*}

%% file: 20_tables/low_resource_wer.tex
\begin{table}[t]
  \centering
  \small
  \setlength{\tabcolsep}{4pt}
  \caption{Word Error Rate (WER) on low-resource ASR tasks. ATLAS reaches competitive results through autonomous research with limited manual intervention during the search loop.}
  \label{tab:low-resource-wer}
  \resizebox{\linewidth}{!}{%
  \begin{tabular}{lccccccc}
    \toprule
    System & ara & tto & uig & mri & gle & kea & wel \\
    \midrule
    Prior works          & 74.3 & 50.6 & 34.6  & 25.8   & 53.6   & 21.3   & 30.8  \\
    Zero-shot MMS     & 73.1 & --   & --    & 23.3 & 61.4 & 15.3 & 32.9 \\
    Zero-shot OmniASR     & 49.5 & --   & --    & 28.8 & 64.0 & 19.6 & 37.5 \\
    Optuna (MMS) & 46.2 & 100.0 & 100.8  & 23.2 & 61.4 & 15.0 & 32.2 \\
    Human             & 44.7 & 102.7& 25.1  & 23.7 & 61.8 & 15.5 & 33.2 \\
    \midrule
    ATLAS search        & 46.4 & 55.8 & 25.1  & 27.1 & 61.9 & 15.5 & 39.6 \\
    \midrule\midrule
    Best non-agent   & 44.7 & 50.6  & 25.1 & 23.2 & 53.6 & 15.0 & 30.8 \\
    $\Delta$ to best & +1.7 & +5.2  & 0.0  & +3.9 & +8.3 & +0.5 & +8.8 \\
    \bottomrule
  \end{tabular}%
  }
    \begin{flushleft}
\footnotesize
\textit{Note:} OmniASR denotes the Omnilingual-ASR~\cite{omnilingual_asr} 1B CTC model.
  Dashes indicate unsupported or excluded zero-shot settings. Best non-agent is the best result among prior works, zero-shot baselines, Optuna, and human tuning.
\end{flushleft}
\end{table}

%% file: 00_sections/04_experiments/06_librispeech.tex
\input{10_figures/program-md}

\subsection{LibriSpeech 100h subset}

We use LibriSpeech 100h subset (LS-100) as a controlled setting to analyze research labor efficiency, including early stopping, knowledge reuse, and search cost.
We use it because LibriSpeech is a well-established and widely understood ASR benchmark,
allowing us to study ATLAS behavior in a familiar experimental environment with a stable recipe.
All methods use the same public ESPnet E-Branchformer recipe\footnote{\url{https://github.com/espnet/espnet/tree/master/egs2/librispeech_100/asr1}} and the same training pipeline.
ATLAS is restricted to training-related choices, such as optimizer settings, scheduler parameters, LoRA configurations, tokenizer settings, and data augmentation, while model implementations and core architectures are fixed.
All LS-100 results are decoded with beam size 1.

Figure~\ref{fig:program-md} shows an example natural-language program file used to guide ATLAS.
Instead of requiring a predefined search grid, the researcher describes optimization directions such as tokenizer or optimizer choices, and ATLAS turns them into concrete experiments.

%% file: 10_figures/program-md.tex
\begin{figure}[t]
  \centering
  \begin{tcolorbox}[
    fontupper=\small,
    left=2mm,
    right=2mm,
    top=1mm,
    bottom=1mm,
    width=\linewidth,
    colback=gray!4,
    colframe=black!60,
  ]
\textbf{ATLAS Objective}

\textbf{Tokenizer}
\begin{itemize}
    \item Currently the number of vocab size is not well investigated. You can look for better vocab size, or vocab type other than BPE.
    \item You may consider BPE dropout if espnet2 tokenizer supports it.
\end{itemize}

\textbf{Optimizer}
\begin{itemize}
    \item Currently using Adam (lr=0.002, weight\_decay=1e-6)
    \item As a side note, there's a historical precedent in ESPnet where Adadelta actually outperformed other optimizers. It might be worth revisiting as a candidate, even if it sounds unconventional.
\end{itemize}
...
  \end{tcolorbox}
  \caption{Example LS-100h program.md file.
Researchers describe the desired optimization in natural language instead of a fixed search space, and ATLAS uses this description to guide autonomous experiments.
}
  \label{fig:program-md}
\end{figure}

%% file: 00_sections/04_experiments/10_low_resource_results.tex

\subsection{Low-Resource ASR}\label{ssec:low_resource_results}

As shown in Table~\ref{tab:low-resource-wer}, ATLAS produced competitive ASR systems in several settings.
For Arabic, Uyghur, Maori, Irish Gaelic, and Kabuverdianu, the WERs obtained by ATLAS were within the same range as the strongest non-agent baselines.
For Totonac and Uyghur, all Optuna trials produced degenerate outputs (WER $\approx$ 100),
consistent with the MMS coverage and transcript-format issues discussed in Section~\ref{ssec:task-and-baseline}.
Totonac illustrates a case where a fixed MMS-based adaptation recipe was not sufficient.
Importantly, the Totonac research objective only listed tokenizer choice as a possible direction;
it did not specify the tokenizer type or vocabulary size, backbone model, or implementation of the successful configuration.
As shown in Table~\ref{tab:low-resource-setup}, the best configuration discovered by ATLAS used \texttt{wav2vec2-XLS-R 300M} with a CTC head and a newly trained tokenizer with vocabulary size 200.
This reflects the difficulty of Totonac as an adaptation target:
it is not well covered by existing multilingual ASR models, and obtaining a compatible high-performing system requires more than ordinary hyperparameter tuning.
The human baseline explored multiple pretrained models under the same compute budget to identify an appropriate backbone, output representation, and tokenizer strategy.
In contrast, ATLAS treated these recipe-level choices as part of the autonomous research loop.
This result highlights the need for research labor scaling to discover workable modeling strategies for under-supported languages.

Table~\ref{tab:low-resource-setup} summarizes the best configurations discovered by ATLAS.
Although all low-resource searches were initialized from the same Whisper-medium LoRA fine-tuning recipe, the final configurations diverged substantially across languages.
ATLAS often moved away from the initial recipe by changing the pretrained model family, output vocabulary, tokenizer construction, or fine-tuning strategy.
For Totonac and Kabuverdianu, ATLAS obtained its best results by training new tokenizers.
This suggests that low-resource ASR adaptation cannot be reduced to tuning a small set of hyperparameters around a single fixed recipe.

Table~\ref{tab:labor_metrics} quantifies this difference between ATLAS and fixed-space hyperparameter optimization.
ATLAS should not be interpreted as a faster optimizer within a fixed hyperparameter space.
Optuna operates over a human-defined and prevalidated MMS fine-tuning space, whereas ATLAS expands the executable search space during the run.
Starting from a single Whisper-medium LoRA recipe, 77 of 124 valid ATLAS trials (62.1\%) moved beyond the initial recipe.
ATLAS also generated 12 implementation files with 4,167 lines of code across multiple model families.
Although this implementation-level exploration introduced execution failures, ATLAS recovered from all diagnosable failures (36/36).
The only unrecovered failures were five host-level CPU out-of-memory terminations in the Maori study, which produced no diagnostic signal beyond a generic \texttt{SIGTERM} log.
By contrast, Optuna's pre-validated search space failed only once across all languages (a genuine OOM in Welsh), but this failure was silently dropped, since Optuna has no mechanism to diagnose or recover from trial-level failures.

\input{10_figures/fig_trajectory}
Figure~\ref{fig:trajectory} shows how ATLAS changed direction during the Arabic search. The agent first tried an XLS-R+CTC recipe, which gave poor validation WER, and then explored several Whisper- and MMS-based alternatives. Some MMS trials failed due to memory or configuration errors, but ATLAS used these failures as evidence to move away from that branch. It eventually returned to Whisper, added LoRA fine-tuning, and improved the best run by freezing the first eight encoder layers. This example highlights a key difference from fixed-space hyperparameter optimization: ATLAS can abandon unpromising branches, recover from failed trials, and revise the recipe based on the search history.



%% file: 10_figures/fig_trajectory.tex
\begin{figure}[t]
  \centering
  \includegraphics[width=\columnwidth]{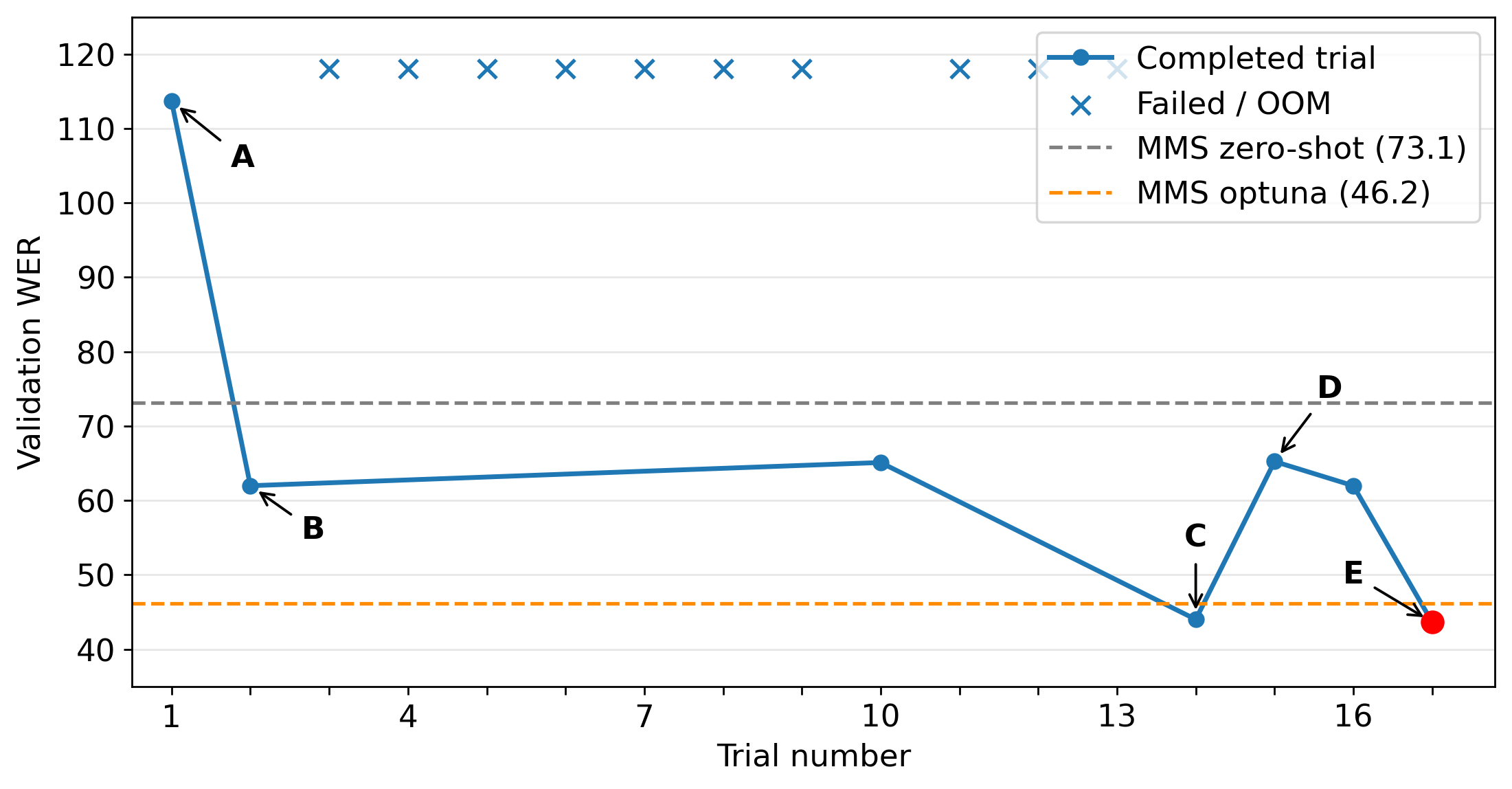}
  \caption{Trajectory on the Arabic ASR task.
Successful trials are plotted by validation WER, while failed trials are shown as event markers.
Labels indicate representative search decisions:
A = XLS-R + CTC with a custom tokenizer,
B = Whisper-medium adapter fine-tuning,
C = Whisper-medium LoRA fine-tuning,
D = Whisper-medium with partial encoder freezing but without LoRA,
and E = Whisper-medium LoRA with the first 8 encoder layers frozen.
The trajectory shows that ATLAS explored multiple models and found the Whisper+LoRA as the best setting.
}
  \label{fig:trajectory}
\end{figure}

%% file: 20_tables/research_labor_metrics.tex
\begin{table}[t]
\centering
\caption{Search-space expansion and failure recovery in optuna and ATLAS}
\label{tab:labor_metrics}
\resizebox{\linewidth}{!}{
\begin{tabular}{lcc}
\hline
Metric & Optuna & ATLAS \\
\hline
Search-space construction & Human-defined & Agent-expanded \\
Scope of search & Fixed MMS FT & Multi-recipe/model \\
Outside initial recipe & -- & 77/124 (62.1\%) \\
New implementation generated & -- & 12 files / 4,167 LOC \\
Failure recovery & 0/1 & 36/41; 36/36 diagnosable \\
\hline
\end{tabular}
}
\vspace{0.5mm}
\begin{flushleft}
\footnotesize
Note: FT denotes fine-tuning. LOC denotes lines of code. Failure-recovery details are discussed in Section~\ref{ssec:low_resource_results}.
\end{flushleft}
\end{table}

%% file: 00_sections/04_experiments/11_ls100_results.tex
\subsection{LibriSpeech 100h: Research Labor Scaling}
\input{20_tables/librispeech_wer}
\input{20_tables/tab_cost}


Table~\ref{tab:librispeech-wer} compares LS-100h settings with and without early stopping and prior experimental knowledge.
Without prior study-level knowledge, ATLAS first explores the space to identify promising settings;
with such knowledge, it can continue the search from previously supported directions.
The early-stopping + knowledge setting improved over plain ES on all reported splits,
reducing WER from 9.6/24.1 to 9.4/23.7 on test-clean/test-other splits.
Although the early-stopping + knowledge setting improved the validation objective, increasing accuracy from 0.938 to 0.942, its test performance was worse than that of the no-early-stopping setting.
This suggests that ATLAS may over-optimize for the metrics exposed during tuning.

%% file: 20_tables/librispeech_wer.tex
\begin{table}[t]
  \centering
  \caption{Word error rate (WER) on LibriSpeech dev/test splits (clean/other) under different training settings.
  \textit{ES} represents early stopping.
  }
  \label{tab:librispeech-wer}
    \begin{tabular}{lrrrr}
      \hline
      Setting & \multicolumn{2}{c}{dev} & \multicolumn{2}{c}{test} \\
      \cline{2-3}\cline{4-5}
      & \multicolumn{1}{r}{clean} & \multicolumn{1}{r}{other} & \multicolumn{1}{r}{clean} & \multicolumn{1}{r}{other} \\
      \hline
      Baseline & 9.4 & 22.3 & 9.7 & 22.4 \\
      No ES & 8.8 & 22.1 & 9.1 & 22.8 \\
      ES & 9.3 & 23.6 & 9.6 & 24.1 \\
      ES + knowledge & 8.8 & 23.5 & 9.4 & 23.7 \\
      \hline
    \end{tabular}%
\end{table}

%% file: 20_tables/tab_cost.tex
\begin{table}[t]
\centering
\small
\caption{Tool usage and LLM-side cost for LS-100h agent decisions.}
\label{tab:cost}
\resizebox{\linewidth}{!}{
  \begin{tabular}{llcccccc}
  \toprule
  \textbf{Setting} & \textbf{Phase}
    & \textbf{Web} & \textbf{Cmd}
    & \textbf{Input} & \textbf{Output} & \textbf{Reason.}
    & \textbf{USD} \\
    &
    & \textbf{calls} & \textbf{calls}
    & \textbf{tok. (k)} & \textbf{tok. (k)} & \textbf{tok. (k)}
    & \\
  \midrule
  No-ES & proposal
    & 6.2 & 3.1 & 178.0 & 3.0 & 1.9 & 0.55 \\
  \multirow{2}{*}{ES} & proposal
    & 6.5 & 3.4 & 177.5 & 3.4 & 2.2 & 0.56 \\
    & stop decision
    & 0  & 0  & 142.8 & 5.5 & 2.4 & 0.54 \\
  \bottomrule
  \end{tabular}
}
\vspace{0.5mm}
\begin{flushleft}
\footnotesize
\textit{Note:} ES = early stopping; No-ES = no early stopping. Token counts are in thousands. USD is estimated from Codex GPT-5.4 credits; reasoning tokens are counted as output tokens.
\end{flushleft}
\end{table}

%% file: 00_sections/04_experiments/12_knowledge_accumulation.tex
\subsection{Knowledge Accumulation}


Beyond final WER, we examine whether ATLAS accumulates trial outcomes into reusable knowledge for later decisions.
In the Totonac experiment, after several alternatives around the best SSL+CTC configuration regressed or failed, ATLAS summarized these outcomes and used the strongest validated run to guide subsequent proposals.
This illustrates the main role of knowledge accumulation in ATLAS.
Previous experiments are converted into knowledge that shapes the later proposals.

We further analyze knowledge accumulation in the controlled LS-100h setting.
When web search was enabled, ATLAS incorporated external evidence: it found prior work suggesting that tokenizer vocabulary size should be selected carefully for LibriSpeech 100h instead of being treated as a fixed default hyperparameter~\cite{ls100_vocab70}.
As shown in Figure~\ref{fig:program-md}, the LS-100h program file described tokenizer tuning only as a natural-language prompt, without specifying an exact vocabulary-size.
ATLAS translated this instruction, together with external evidence, into concrete tokenizer experiments in both the early-stopping and no-early-stopping settings.
This demonstrates how ATLAS combines a high-level natural-language research objective with accumulated and externally retrieved evidence to instantiate concrete follow-up experiments.

%% file: 00_sections/04_experiments/13_cost.tex
\subsection{Cost}
Early stopping revealed a trade-off between GPU-side efficiency and LLM-side cost.
In this experiment, ATLAS made a stopping decision every 10 epochs, with each trial allowed to train for up to 100 epochs.
With early stopping enabled, the average number of trained epochs decreased to 72.1, showing that ATLAS avoided spending full training budgets on unpromising configurations.
However, this schedule also meant that a typical trial required approximately seven stopping-decision calls in addition to the initial proposal call.
As shown in Table~\ref{tab:cost}, a stopping-decision call used a comparable number of tokens (142.8k input, 5.5k output plus 2.4k reasoning) to a proposal call (177.5k input, 3.4k output plus 2.2k reasoning).
This shows that early stopping reduces GPU computation but shifts part of the cost to repeated LLM reasoning, making the stopping interval a system-level design choice.



%% file: 00_sections/05_discussion/index.tex
\section{Failure Analysis and Limitations}
The experiments also revealed two important limitations.
First, ATLAS recovered from explicit execution failures but struggled with silent semantic bugs.
We observed this issue in a separate attempted extension using the OWSM V4 encoder-decoder model.
The initial recipe did not correctly set the language ID, so the default value, English, was used for all target languages.
The training and decoding pipeline still executed, but the resulting WER values were high.
Because the failure did not appear as a clear runtime error, ATLAS repeatedly tried alternative configurations without identifying the root cause.
This bug had to be found and corrected by human inspection, and the affected OWSM V4 encoder-decoder experiments were not included in the main results.

Second, ATLAS may remain sensitive to the initial prompt and exposed tuning metrics.
For example, prompts suggesting MMS biased the search toward MMS-based configurations, while LS-100h early-stopping + knowledge improved the validation objective but degraded test WER relative to no early stopping.
This suggests that exploration boundaries and metric design still require human guidance.
Moreover, all results reflect single stochastic agent runs, so measuring run-to-run variability remains future work.

Finally, ATLAS's proposals draw on three entangled knowledge sources: empirical evidence from its own trials, prior knowledge in the underlying LLM, and web retrieval. We do not quantify the contribution of each source to the final configurations as it does not affect our central claim (reducing the human labor of iterative adaptation); disentangling them, e.g., by ablating web retrieval, remains future work.
These limitations define the current role of ATLAS: it scales the experimental loop, but does not eliminate the need for human control.
Human researchers still need to specify promising directions, inspect anomalous results, and intervene when failures are semantic rather than execution-level.

%% file: 00_sections/06_conclusion.tex
\section{Conclusion}


We introduced ATLAS, an agentic workflow for scaling research labor in low-resource ASR.
Starting from the same Whisper-medium LoRA recipe, ATLAS autonomously explored different backbones, tokenizers, and adaptation strategies across languages, reaching within 5 WER of the best non-agent result on four of seven tasks.
Controlled LS-100h experiments further showed that accumulated knowledge can guide subsequent experiments, while early stopping revealed a trade-off between GPU computation and LLM reasoning cost.
These results suggest that autonomous agents can reduce human effort in iterative ASR adaptation by keeping experimental loops active and accumulating reusable knowledge.
ATLAS is released as an open-source workflow for reproducible autonomous speech research within ESPnet-3.

%% file: 00_sections/xx_acknowledgment.tex
\section*{Acknowledgment}
Experiments of this work used the Bridges2 system at PSC through allocations CIS210014 and IRI120008P from the Advanced Cyberinfrastructure Coordination Ecosystem: Services \& Support (ACCESS) program, supported by National Science Foundation grants \#2138259,\#tel:2138286, \#tel:2138307, \#tel:2137603, and \#tel:2138296.